\pdfoutput=1
\documentclass[sigconf,nonacm]{acmart}
\renewcommand\footnotetextcopyrightpermission[1]{}
\usepackage{booktabs}
\usepackage{listings}
\usepackage{pgfplots}
\usepgfplotslibrary{groupplots}
\usetikzlibrary{positioning, arrows.meta}
\pgfplotsset{compat=1.18}
\definecolor{dbisorange}{HTML}{EB6834}
\definecolor{belowc}{HTML}{B0302A}
\newcommand{\below}[1]{\textcolor{belowc}{#1}}
\newcommand{\name}{Deblurring~Is~Solved}
\newcommand{\dbis}{dbis}
\newcommand{\dbisf}{dbisf}
\newcommand{\projecturl}{\url{https://deblurring.io/}}
\begin{document}

\title{\name{}: An Open Framework for Making Motion Deblurring Reproducible and Accessible}

\author{Nikita Alutis}
\orcid{0009-0007-6825-9720}
\affiliation{%
  \institution{Lomonosov Moscow State University}
  \city{Moscow}
  \country{Russian Federation}}
\email{nikita.alutis@graphics.cs.msu.ru}

\author{Egor Chistov}
\orcid{0009-0004-6156-195X}
\affiliation{%
  \institution{Lomonosov Moscow State University}
  \city{Moscow}
  \country{Russian Federation}}
\email{egor.chistov@graphics.cs.msu.ru}

\author{Dmitriy Vatolin}
\orcid{0000-0002-8893-9340}
\affiliation{%
  \institution{Lomonosov Moscow State University}
  \city{Moscow}
  \country{Russian Federation}}
\email{dmitriy@graphics.cs.msu.ru}

\begin{abstract}
More than a hundred motion deblurring methods have released code and weights, but their reported results are rarely comparable. The same NAFNet-64 weights, for example, score 33.08 or 33.71\,dB on GoPro depending on a test-time option, and papers also differ in test frames, input variants, and GPUs. We present \name{} (\dbis{}), a framework that puts these methods under one evaluation
protocol and one interface. It includes a benchmark, a public leaderboard, and a model zoo with
clean rewrites of the networks in plain PyTorch and optimized versions of these rewrites. The
benchmark runs 105 methods with their released weights and original code on eight test sets, scores every output frame with 10 metrics and measures latency on one GPU. Using the benchmark, we find that rankings on GoPro, the dataset
most papers report, are a poor guide to performance on other test sets. Across 118
GoPro-trained variants, the Spearman correlation between PSNR on GoPro and on the real-blur
BSD dataset is $-0.02$, and the best method on GoPro scores below the unprocessed input on BSD. The leaderboard, all scores, the pip package and 374 models are available at \projecturl{}.

\end{abstract}


\maketitle

\begin{figure}[t]
  \centering
  \includegraphics[width=\columnwidth]{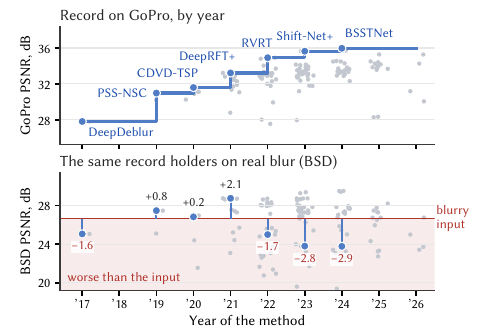}
  \vspace{-5mm}
  \caption{Records on GoPro have not carried over to real blur. Top: the best GoPro-trained method published up to
  each year. Bottom: each record holder on BSD (2\,ms/16\,ms), labeled with its gain or loss against the blurry input
  in dB. The last three, RVRT, Shift-Net+ and BSSTNet, score below the input. Gray dots are the 118 GoPro-trained
  variants of the benchmark, spread within their year.}
  \Description{Top: a step plot of the best GoPro PSNR so far, rising from 27.83 dB (DeepDeblur, 2017) to 35.97 dB (BSSTNet, 2024). Bottom: one stem per record holder from the 26.63 dB of the blurry input on BSD to its BSD PSNR: DeepDeblur -1.6, PSS-NSC +0.8, CDVD-TSP +0.2, DeepRFT+ +2.1, RVRT -1.7, Shift-Net+ -2.8, BSSTNet -2.9 dB.}
  \label{fig:teaser}
\end{figure}

\section{Introduction}

Since DeepDeblur and its GoPro dataset~\cite{Nah_2017_CVPR}, most motion deblurring methods have been networks
trained on synthetic blur. More than a hundred of them have released code and weights, among them multi-scale
CNNs~\cite{MIMO-UNet, NAFNet}, transformers~\cite{Restormer, FFTformer, Stripformer}, state space
models~\cite{EVSSM, XYScanNet} and video networks with alignment and memory~\cite{BasicVSR++, RVRT, BSSTNet, Turtle}.

Their papers report GoPro results on the blurred input~\cite{DeblurGAN,DeblurGANv2,DMPHN} or on the
gamma-corrected blurred input~\cite{Nah_2017_CVPR,STDAN2022,IFIRNN}, on all frames or on a
subset~\cite{IFIRNN,CDVD-TSP,Shift-Net}, and at full or reduced resolution~\cite{IFIRNN,ESTRNN,MemDeblur}. Some add
tiling~\cite{HINet,DeepRFT,VRT}, test-time local converters (TLC)~\cite{TLC,NAFNet,UFPNet,MSFSNet} or
self-ensembling~\cite{MIMO-UNet,RADN,EDVR}, and their complexity is often reported for a single 256$\times$256
input~\cite{HINet,NAFNet,UFPNet}. Runtimes also come from different GPUs. Leaderboards that collect reported numbers inherit these
inconsistencies, and Papers with Code, the largest of them, is no longer available. Most methods are also trained and evaluated on GoPro alone, so the majority of the papers say little about real blur. In Figure~\ref{fig:teaser}, the GoPro record gains 8\,dB from 2017 to
2024, while its last three holders score below the unprocessed input on real blur. Open toolboxes~\cite{BasicSR,MMagic,KAIR,SimDeblur} do not evaluate released checkpoints at scale or measure latency on fixed hardware and optimization protocols (Table~\ref{tab:toolboxes}).

We present \name{} (\dbis{}), a framework which includes an open benchmark and a model zoo for motion deblurring. We run the released checkpoints of 105
methods through their original code on the same test sets,
score each output frame with 10 metrics, and measure latency on one Nvidia A100. We also re-implement the networks in plain PyTorch with a common interface
(Section~\ref{sec:dbis}). We make three contributions:
\begin{itemize}
\item A public benchmark with a unified protocol  (Section~\ref{sec:protocol}) at \projecturl{} on synthetic and real blur, a pip package and Hugging Face collection of datasets and methods.
\item \dbis{} and \dbisf{}, 258 model variants in plain PyTorch, one for each ported checkpoint and inference setting. 116 optimized versions with a median speedup of 2.0$\times$ across methods and much smaller model weights.
\item Evidence that rankings on GoPro transfer poorly to other test sets, and that near the top of the GoPro ranking
0.26\,dB costs 8.5 times the latency (Section~\ref{sec:results}).
\end{itemize}

\section{Benchmark and Package}

\subsection{Evaluation protocol}\label{sec:protocol}
When deblurring paper is released, it often includes several checkpoints, either trained on different data, or packing some additional inference features like TLC. We call each unique combination of training data and inference mode a variant. We wrote a small adapter and ran each method through it. This adapter calls its original code in its own environment, with package versions pinned by the original requirements file. By default, we evaluate the GoPro-trained variant of each method on every test without fine-tuning, and we report other checkpoints as separate variants labeled by their training data.

During testing, we process full frames one at a time. Each frame is padded by replication to a multiple of the network's stride, and the output is cropped back. Tiling, TLC and self-ensembling stay off unless a published result depends on them, in which case that setting becomes a variant of its own. A network runs in float16 if its PSNR on the first 20 GoPro frames stays within 0.05\,dB of float32. Video methods process whole sequences with their own clip or window scheme. We round outputs to 8-bit RGB and store them losslessly as FFV1~\cite{FFV1} with a checksum per frame, so that new metrics can be computed without running the methods again.

PSNR~\cite{huynhthu2008psnr}, SSIM~\cite{wang2004ssim} and LPIPS~\cite{zhang2018lpips} with AlexNet features are
computed per frame and averaged over each test set. MS-SSIM~\cite{wang2003msssim}, LPIPS with VGG features,
DISTS~\cite{ding2022dists} and the no-reference PaQ-2-PiQ~\cite{ying2020paq2piq}, MUSIQ~\cite{ke2021musiq} and
CLIP-IQA+~\cite{wang2023clipiqa} come from a single pinned version of pyiqa~\cite{pyiqa}, while
BASED-4~\cite{alutis2023based} compares each output with its blurry input. For RealBlur we follow the official
evaluation with ECC alignment~\cite{evangelidis2008ecc}. Latency is the time per output frame at
1280$\times$720 on one A100, in the fastest precision and compilation mode~\cite{PyTorch2} whose output stays
within 0.05\,dB of float32. A video method that needs a window of input frames for each output frame is charged for
the whole window.

\subsection{Methods and test sets}
The 105 methods we measure date from 2017 to 2026. They include image and video networks built from CNNs, transformers, state space models and diffusion models~\cite{DiffPlugin, PromptFix}, and several of them are all-in-one restoration models. GoPro~\cite{Nah_2017_CVPR} (1,111 frames), REDS~\cite{Nah_2019_CVPR_Workshops_REDS} (3,000), DVD~\cite{su2017deep} (1,000) and MIORe~\cite{Ciubotariu_2025_ICCV} (300 single frames) average consecutive frames of high-speed video. BSD~\cite{ESTRNN, zhong2023real} (3,000) and
RealBlur-J and RealBlur-R~\cite{rim_2020_ECCV} (980 each) capture real blur with a beam splitter, and GS-Blur~\cite{NEURIPS2024_e2df4553} (1,000) renders it from 3D scenes. Video methods are evaluated on the four video sets (GoPro, REDS, DVD and BSD) and image methods on all eight test sets.

\begin{table}[t]
  \caption{Open-source toolboxes with motion deblurring weights. Counts are methods with released deblurring
  checkpoints, checked on December 2, 2026.}
  \label{tab:toolboxes}
  \footnotesize
  \setlength{\tabcolsep}{2.6pt}
  \begin{tabular}{@{}l c c c c c@{}}
    \toprule
     & BasicSR & MMagic & KAIR & SimDeblur & Ours \\
    \midrule
    Methods with weights        & 1    & 3       & 2    & 9    & \textbf{105} \\
    Motion blur test sets       & 1    & 4       & 3    & 4    & \textbf{8} \\
    Latency on fixed hardware   & --   & --      & --   & --   & yes \\
    Checked against original code & -- & partly & --   & --   & yes \\
    Faster versions             & --   & --      & --   & --   & yes \\
    Weights on Hugging Face     & --   & --      & --   & --   & yes \\
    Leaderboard website         & --   & --      & --   & --   & yes \\
    pip install                 & yes  & yes     & --   & --   & yes \\
    Last commit                 & 2024 & 2024    & 2024 & 2023 & 2026 \\
    \bottomrule
  \end{tabular}
\end{table}

\subsection{\dbis{}: the networks in plain PyTorch}\label{sec:dbis}
Each method in \dbis{} has one folder, in which \texttt{net.py} holds the network, \texttt{encoder.py} its feature
extractor and \texttt{blocks/} everything else. The code is stripped down to the most readable and compact form. This results in much faster import of different methods, for example, importing NAFNet-64 takes 6\,ms instead of 1.6\,s with its original
repository. The weights are converted once to the safetensors format. All models load and run through the same two calls,
\texttt{dbis.load} and \texttt{net.restore} (Listing~\ref{lst:api}). \texttt{net.restore} accepts an image, a clip or
a video, and its options, such as tiling and precision, default to the leaderboard settings. We compare the
outputs of each port with those of the original code on frames from one GoPro sequence. We call a port exact if no
output value differs by more than $10^{-4}$ on the network's own output scale and the PSNR differs by at most
0.0005\,dB, and close if the differences stay within $10^{-2}$ and 0.01\,dB. In every close port the difference comes
from float16 or from a replaced CUDA kernel.

\begin{lstlisting}[float=t, caption={Installing the package and running any of the 374 models. Weights are downloaded from Hugging Face on first use and verified by SHA-256.}, label=lst:api]
pip install git+https://github.com/illaitar/deblurring-is-solved

import dbis
net = dbis.load("dbisf-NAFNet-64")    # any of the 374 models
out = net.restore(frames)             # an image, a clip or a video
enc = dbis.load_encoder("dbis-Restormer")   # its features

python -m dbis.run dbisf-NAFNet-64 blurry.png sharp.png
\end{lstlisting}

\subsection{dbisf: optimized versions}
\dbisf{} starts from the \dbis{} code of each network. We fold normalization layers into the adjacent convolutions and run the network in float16 with a channels-last memory layout. When the full forward pass does not compile, we compile the heaviest blocks one at a time. Dynamic convolutions and scans get autotuned kernels, and tiled methods use fewer, larger tiles. The weights are stored at reduced precision and compressed with Zstandard~\cite{zstandard}. We publish a \dbisf{} model only if its mean PSNR stays within 0.05\,dB of the original code on every test set it is evaluated on. The largest drop among the published models is 0.045\,dB. For the main
model of each method, the median speedup over the original code is 2.0$\times$ (35$\times$ at most), and the median weight file is 4.1$\times$ smaller.

\subsection{Distribution, extensibility and license}
\begin{figure}[t]
  \centering
  \includegraphics[width=\columnwidth]{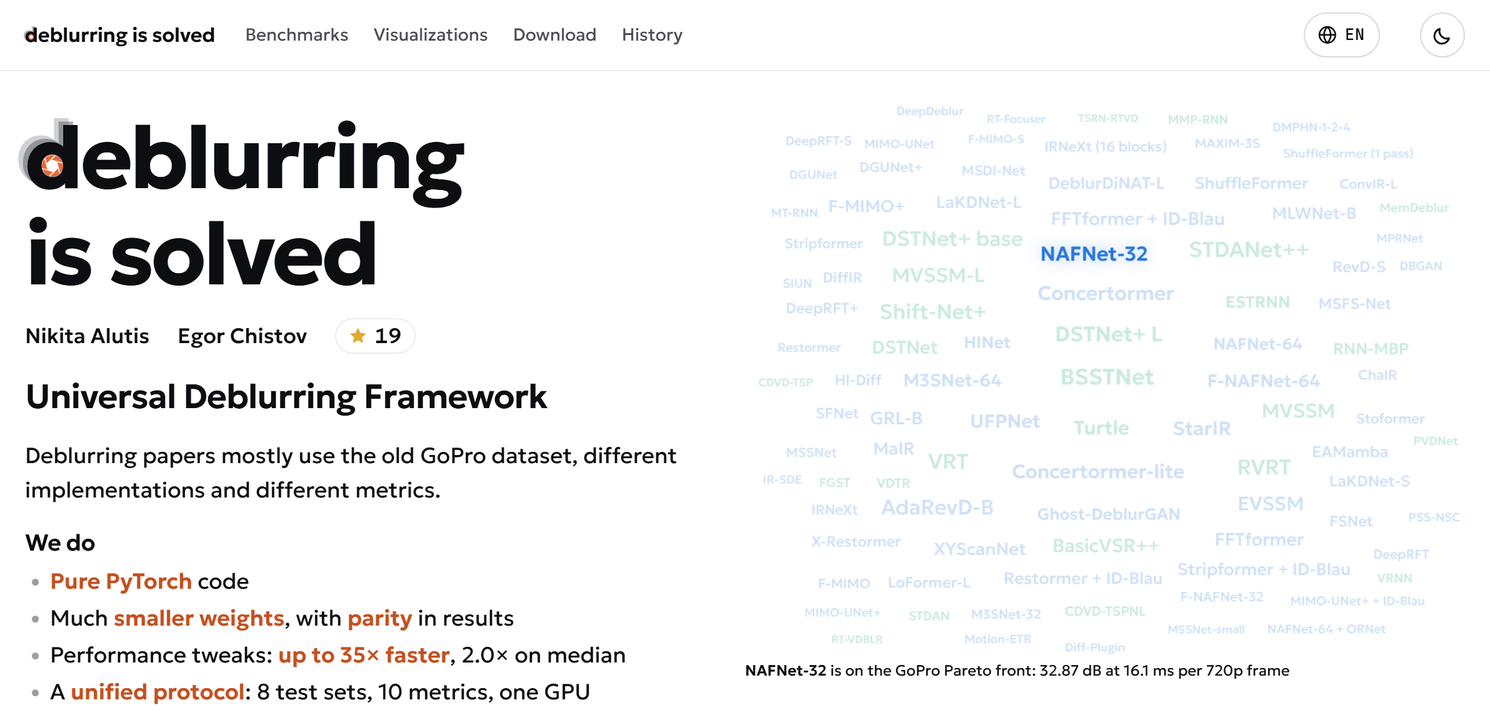}\\[1pt]
  {\sffamily\scriptsize (a) Home page with the project summary and the names of the benchmarked networks}\\[4pt]
  \includegraphics[width=\columnwidth]{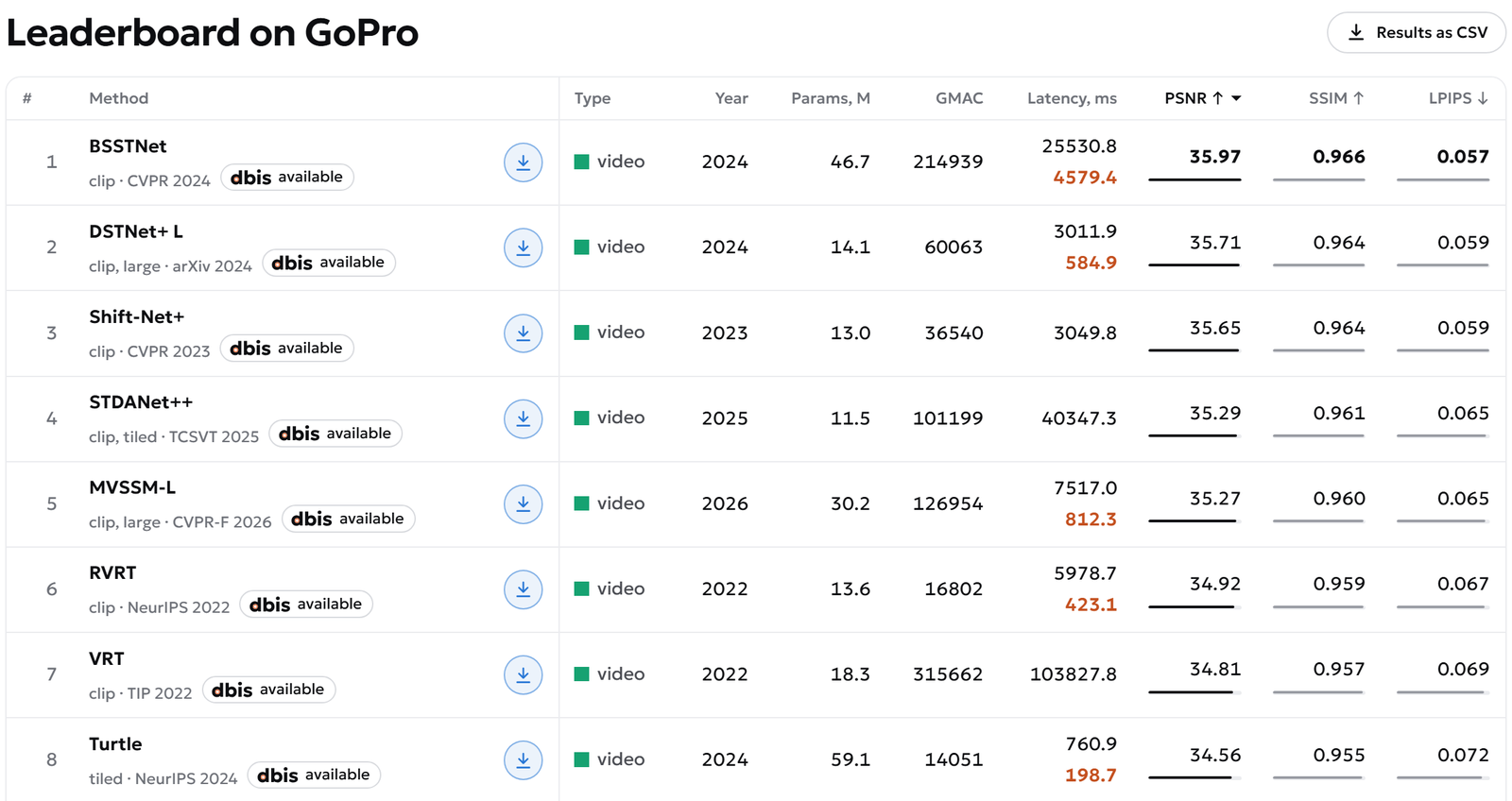}\\[1pt]
  {\sffamily\scriptsize (b) Leaderboard. Each entry links to its \dbis{} model, and orange latencies belong to \dbisf{}}
  \caption{Two views of the website. All tables can be filtered by training set and exported as CSV.}
  \Description{Screenshots of the website: the home page with the project title, a summary of what the framework provides and a cloud of method names, and a leaderboard table with method, type, year, parameters, GMAC, latency and metrics.}
  \label{fig:site}
\end{figure}

The package installs with pip from the GitHub repository and depends only on PyTorch~\cite{PyTorch}, NumPy,
safetensors and Zstandard. The 374 models are stored in one Hugging Face repository, where each model has a folder
with its weights, a JSON card and the license of its source, and \texttt{dbis.load} downloads only the files it needs.
The website \projecturl{} hosts the interactive leaderboard, a side-by-side frame viewer and per-block parameter breakdowns of the networks (Fig.~\ref{fig:site}).

Adding a
method takes an adapter with two functions for the benchmark and one folder for \dbis{}. Our code is released under
the MIT License. Ported networks and weights keep the licenses of their sources, which we list for every model. Of
the 212 upstream sources named in the model cards, 106 use permissive licenses, 11 use GPL or AGPL, 37 allow only non-commercial use and 58
do not state any license.

\section{Benchmark Results}\label{sec:results}

\subsection{Setup}
All runs use one Nvidia A100 per job on the MSU-270 cluster. Scoring runs in a separate environment on the stored
outputs, and RealBlur uses the package versions that its official script requires. All numbers come from release v0.4.1 of the repository.

\begin{table*}[t]
  \caption{The 16 image networks with the best GoPro PSNR. Each row is the GoPro-trained variant of a method with the
  best GoPro PSNR, and every column, latency included, refers to that variant. PSNR is in dB, after the official ECC
  alignment for RealBlur. Bold marks the best value in each PSNR column, underline the second, and red a score below
  the blurry input. Latency is per 1280$\times$720 frame on one A100 with the original code. All 105 methods, video
  networks included, are at \url{https://deblurring.io} (snapshot of December 2, 2026).}
  \label{tab:leaderboard}
  \footnotesize
  \setlength{\tabcolsep}{3.6pt}
  \begin{tabular}{@{}l r r r r r r r r r r@{}}
    \toprule
    Method & GoPro & REDS & BSD & DVD & RealBlur-J & RealBlur-R & GS-Blur & MIORe & Latency & Params (M) \\
    \midrule
EVSSM~\cite{EVSSM} & \textbf{34.51} & 26.91 & \below{24.31} & 28.19 & \below{27.51} & \below{34.42} & \below{22.68} & \below{30.09} & 2.7\,s & 17.1 \\
AdaRevD-B~\cite{AdaRevD} & \underline{34.50} & \underline{27.66} & \textbf{29.40} & \underline{30.36} & \underline{30.12} & \underline{36.56} & \textbf{25.00} & 32.57 & 931\,ms & 152.4 \\
Concertormer~\cite{Concertormer} & 34.41 & 27.35 & 27.28 & 29.55 & 28.82 & 36.19 & 23.88 & 32.41 & 449\,ms & 50.5 \\
FFTformer + ID-Blau~\cite{FFTformer,ID-Blau} & 34.29 & \below{24.37} & \below{22.58} & 27.94 & \below{24.85} & 35.40 & \below{21.13} & \below{25.09} & 727\,ms & 16.6 \\
StarIR~\cite{StarIR} & 34.27 & 26.93 & \below{25.95} & 28.45 & 28.29 & 35.48 & \below{19.40} & \below{30.49} & 365\,ms & 18.7 \\
UFPNet~\cite{UFPNet} & 34.09 & \textbf{27.67} & \underline{29.26} & 30.27 & \textbf{30.33} & \textbf{36.82} & 24.74 & 32.05 & 122\,ms & 80.3 \\
GRL-B~\cite{GRL} & 33.93 & 27.10 & 27.23 & 29.78 & 28.43 & 36.14 & 23.72 & 32.16 & 11.0\,s & 19.8 \\
XYScanNet~\cite{XYScanNet} & 33.91 & 26.89 & \below{23.24} & 28.45 & 28.33 & 36.10 & \below{23.24} & \below{29.59} & 414\,ms & 63.5 \\
F-NAFNet-64~\cite{F-NAFNet} & 33.85 & \below{25.38} & \below{26.25} & 29.46 & 28.05 & 35.85 & 23.74 & \below{29.59} & 75\,ms & 68.0 \\
MLWNet-B~\cite{MLWNet} & 33.83 & \below{23.98} & \below{25.00} & 30.10 & \below{26.36} & 35.82 & \below{23.33} & \below{20.34} & 99\,ms & 95.1 \\
M3SNet-64~\cite{M3SNet} & 33.73 & 26.92 & 27.04 & 29.63 & 28.97 & 36.17 & 24.62 & 31.60 & 48\,ms & 66.4 \\
LaKDNet-L~\cite{LaKDNet} & 33.72 & 27.03 & \below{26.629} & 29.48 & 28.59 & 36.08 & 23.69 & 32.11 & 259\,ms & 37.5 \\
NAFNet-64~\cite{NAFNet} & 33.71 & 26.66 & \below{25.34} & 29.61 & 28.32 & 35.97 & \below{23.22} & \below{29.03} & 35\,ms & 67.9 \\
MaIR~\cite{MaIR} & 33.69 & 27.25 & 28.20 & 29.70 & 29.15 & 36.28 & \underline{24.79} & \textbf{32.94} & 11.6\,s & 26.3 \\
Stripformer + ID-Blau~\cite{Stripformer,ID-Blau} & 33.66 & 27.18 & 27.75 & 30.07 & 28.95 & 36.09 & 24.28 & \underline{32.90} & 76\,ms & 19.7 \\
DeblurDiNAT-L~\cite{DeblurDiNAT} & 33.63 & 27.00 & 27.92 & \textbf{30.39} & 28.98 & 36.09 & 24.64 & 32.70 & 236\,ms & 16.1 \\
\midrule
\textit{Blurry input} & 25.64 & 26.27 & 26.63 & 27.29 & 27.68 & 35.35 & 23.48 & 30.88 & & \\
    \bottomrule
  \end{tabular}
\end{table*}

\subsection{Results}

\paragraph{Leaderboard.} Video networks rank highest on GoPro, led by BSSTNet~\cite{BSSTNet} with 35.97\,dB at
25.5\,s per frame. Among the 16 best image networks (Table~\ref{tab:leaderboard}), EVSSM~\cite{EVSSM} leads on GoPro
with 34.51\,dB but scores below the blurry input on five of the other seven sets, where AdaRevD-B and UFPNet take five
of the seven best scores.

\begin{figure}[t]
  \centering
  \includegraphics[width=\columnwidth]{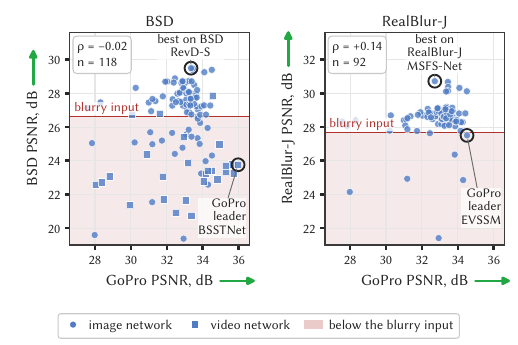}
  \vspace{-5mm}
  \caption{Rankings on GoPro do not carry over to real blur. Each GoPro-trained variant is placed by its PSNR on
  GoPro and on BSD or RealBlur-J (only image networks run on RealBlur-J), and up and right is better. Points in the
  shaded band score below the blurry input. They include the best method on GoPro in each panel, BSSTNet with 23.76
  versus 26.63\,dB on BSD and EVSSM with 27.51 versus 27.68\,dB on RealBlur-J. $\rho$ is the Spearman rank
  correlation.}
  \Description{Two scatter plots. Left: GoPro PSNR against BSD PSNR for 118 variants, with no visible trend and many points below the line of the blurry input, including the GoPro leader BSSTNet. Right: GoPro PSNR against RealBlur-J PSNR for 92 image variants, with a weak trend and the GoPro leader among them, EVSSM, just below the input.}
  \label{fig:transfer}
\end{figure}

\paragraph{Transfer across test sets.} For the GoPro-trained variants (Fig.~\ref{fig:transfer}), the Spearman
correlation between PSNR on GoPro and on
another test set reaches 0.38 at most (DVD and RealBlur-R) and falls to $-0.02$ on BSD over 118 variants and to
$-0.07$ on GS-Blur over 92 image variants. On BSD, 48 of the
118 variants score below the blurry input, among them BSSTNet, the best method on GoPro. Video networks suffer most,
with 23 of 26 below the input compared with 25 of 92 image networks. We suspect that the main cause is the way
the blur is formed. GoPro blur is a plain average of sharp frames, while BSD records a real exposure with its own noise
and camera response. REDS averages frames interpolated to a higher frame rate through a camera response, and
GS-Blur renders blur from 3D scenes. RealBlur~\cite{rim_2020_ECCV} reports a
similar drop for networks trained on synthetic blur, and even on the synthetic REDS, 14 of the 118 variants score
below the input, BSSTNet among them. Checkpoints
trained on the matching data do far better, and the best of them lead the best GoPro-trained ones by 8.3\,dB on
REDS, 5.0\,dB on BSD and 4.4\,dB on RealBlur-J.

\begin{figure*}[t]
  \centering
  \includegraphics[width=\textwidth]{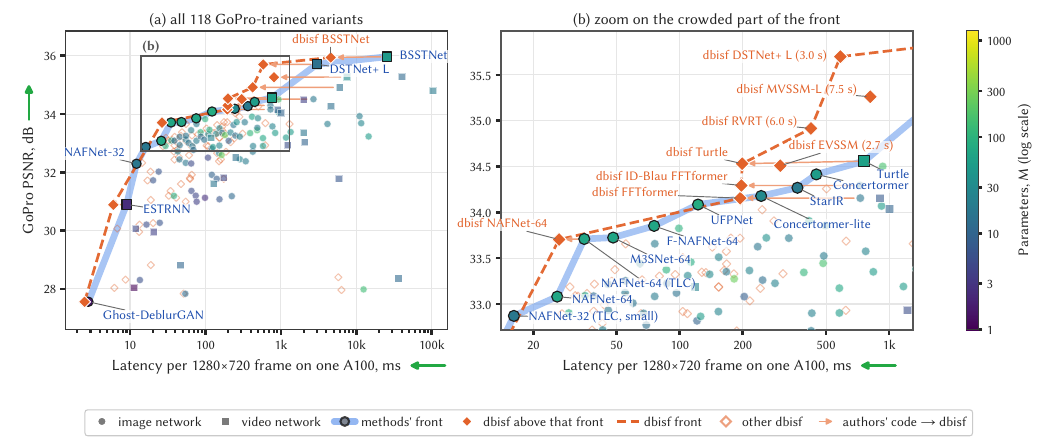}
  \vspace{-5mm}
  \caption{\dbisf{} moves the upper end of the GoPro front to lower latency. Each point is a GoPro-trained variant of
  the original code, colored by its number of parameters, and diamonds are \dbisf{} versions. Panel (a) shows all 118
  variants and (b) the crowded part of the front. Up and left is better. Arrows lead from the original code to the
  \dbisf{} versions above the Pareto front of the methods. In (b), a time in parentheses is the latency of the
  original code when it lies outside the panel.}
  \Description{Two scatter plots of GoPro PSNR against latency on a log scale, colored by the number of parameters. A thick light-blue line joins the front of the methods, from Ghost-DeblurGAN at 2.8 ms to BSSTNet at 25.5 s. Orange diamonds mark the faster dbisf versions, eleven of them above that front, with arrows from the authors' code. The right panel enlarges the region from 14 ms to 1.3 s and from 32.7 to 36 dB, where every point on the front is named.}
  \label{fig:plane}
\end{figure*}

\paragraph{Speed.} Along the GoPro front (Fig.~\ref{fig:plane}) latency grows by almost four orders of
magnitude, from 2.8\,ms for Ghost-DeblurGAN~\cite{Ghost-DeblurGAN} at 27.56\,dB to 25.5\,s for BSSTNet at
35.97\,dB. Near the top, BSSTNet improves on DSTNet+ L~\cite{DSTNetPlus} by 0.26\,dB but takes 8.5 times as long. With \dbisf{}, DSTNet+ L and BSSTNet run about five times faster (585\,ms and 4.6\,s) and
lose 0.01 and 0.02\,dB, so both lie above the Pareto front of the original methods.

\paragraph{Fidelity.} On the full GoPro test set, \dbis{} and the original code give the same mean PSNR to the fourth
decimal place for NAFNet-64, BSSTNet, DSTNet+ L and Turtle (33.7103\,dB for NAFNet-64).

\section{Limitations}
We evaluate released weights and do not retrain, so each method is evaluated with the training data its authors chose,
and the transfer results describe checkpoints together with their training data. All timings come from one GPU type.
The metrics are computed per frame and do not capture temporal flicker. Some methods could not be run because their weights are
missing or they depend on services that no longer exist, and the repository lists each of them with the reason.

\section{Conclusion}
\name{} evaluates the released weights of 105 motion deblurring methods under a single protocol and releases the
networks in plain PyTorch. Progress measured on GoPro carries over weakly to other test sets and not at all to BSD
and GS-Blur, so we recommend reporting results on BSD or RealBlur-J next to GoPro. Despite the name of the project, motion
deblurring is far from solved on real blur. We will keep adding methods, and we accept new ones as pull requests.

\begin{acks}
The computations were performed on the MSU-270 supercomputer of Lomonosov Moscow State University. Special thanks to all contributors to our repository and our website maintainers.
\end{acks}

\newpage

\bibliographystyle{ACM-Reference-Format}
\bibliography{refs_methods,refs_datasets,refs_metrics,refs_protocol_2026-12-04}

\end{document}